\documentclass[3p,authoryear,nopreprintline]{elsarticle}

\usepackage[T1]{fontenc}
\usepackage[utf8]{inputenc}
\usepackage{times}
\usepackage{amsmath,amssymb,amsthm}
\usepackage{booktabs,array}
\usepackage{graphicx}
\usepackage{tikz}
\usetikzlibrary{positioning,arrows.meta,calc,fit,shapes.geometric}
\usepackage[hidelinks]{hyperref}
\newtheorem{tanim}{Definition}
\newtheorem{onerme}{Proposition}

\newcommand{\tok}{\mathrm{tok}}
\newcommand{\typ}{\mathrm{typ}}
\newcommand{\C}{\mathcal{C}}
\newcommand{\V}{\mathcal{V}}
\newcommand{\T}{\mathcal{T}}

\begin{document}

\begin{frontmatter}

\title{What Do Converging Representations Share? A Channel-Theoretic Content Decomposition of Cross-Modal Alignment}

\author{Fatih Kutlu}
\ead{fatihkutlu@yyu.edu.tr}
\address{Department of Artificial Intelligence and Robotics, Van Y\"{u}z\"{u}nc\"{u} Y{\i}l University, Van, T\"{u}rkiye}

\begin{abstract}
The Platonic Representation Hypothesis holds that the representations of models trained on different modalities converge, as scale grows, toward a shared model of reality. The debate has focused on how similar two representations are, leaving open which content the similarity comes from. This study formalizes that question with the channel theory of Barwise and Seligman. Models are defined as components connected by infomorphisms to a common core that represents the world. In this framework, the content that two models can share is shown to be bounded by the content visible in both observations, and decoding a content from both models is shown to be insufficient for it to contribute to alignment. To decompose alignment into content types, a method based on input-level removal and exact Shapley values over 64 subsets is proposed; on controlled data, every intervention is verified by an impossibility certificate. Preregistered experiments between separately trained DINOv2 vision and Qwen2.5 language models on CLEVR-like scenes and on COCO yield the following findings. The observed alignment does not arise from a shared shortcut. Alignment is carried by a narrow slice of content: object size in controlled scenes, and object nouns, which account for 71\% of the gain over the caption skeleton, in natural data. Although color is decoded with high accuracy in both modalities, it does not contribute to the alignment of separately trained models. In natural data, the small contribution of color words is independent of the color in the image and persists unchanged on grayscale images. Caption length also affects alignment independently of content, and in the intermediate layers of the language model the variance concentrates in a few dimensions that track length. The results indicate that measured convergence lies in the content that is visible in both observations and varies most in the data.
\end{abstract}

\begin{keyword}
Platonic representation hypothesis \sep cross-modal alignment \sep channel theory \sep infomorphism \sep Shapley decomposition \sep preregistered experiment
\end{keyword}

\end{frontmatter}

\section{Introduction}\label{sec:giris}

Do two models trained in ignorance of each other see the same world in the same way? This old question has become a measurable claim with the rise of large-scale representation learning. \citet{huh2024platonic} showed that the neighborhood relations among data points in vision and language models grow closer as model capability increases, and interpreted this convergence as a sign that different modalities are moving toward a shared model of reality. Under the name Platonic Representation Hypothesis, this interpretation quickly became one of the most debated ideas in the field, because, if true, it implies that the choice of modality loses its importance in the long run and that every sufficiently large model arrives at the same internal world.

The evidence for the hypothesis is currently being questioned from three directions. The first concerns measurement: \citet{groger2026aristotelian} showed that the scores of common similarity measures inflate systematically with network width and depth; after permutation calibration, convergence in global measures largely disappears, whereas agreement among local neighborhoods persists. \citet{koepke2026cave} showed that the same mutual-neighbor agreement drops sharply as the gallery grows from thousands to millions of samples, and that the assumption of one-to-one correspondence favors alignment, which decreases once the many-to-many structure of real image--text data is taken into account. \citet{you2026structure} argued that what converges is relational structure rather than metric geometry, and \citet{shi2026lattice} that these views arise because different alignment measures occupy different points of a single lattice. The second concerns theory: \citet{balestriero2026platonic} proved a convergence theorem for JEPAs that use two observations of a common scene as a positive pair, and \citet{li2026samestate} showed that this theorem becomes vacuous under same-state pairs. The third is conceptual: recalling Fodor's disjunction problem \citep{fodor1990}, \citet{landau2026representation} argued that similarity measures based on covariation cannot determine representational content. Two models may resemble each other not because they encode the same properties of the world, but because they capture the same formal regularities or the same spurious correlations.

All parties to this debate measure the same kind of quantity: \emph{how much} two representations resemble each other. Considerable progress has been made on which measure should be used, at which scale and under which matching protocol; yet the question of \emph{which content} the measured similarity comes from has remained open. This gap is not a technical detail. The claim that convergence points to a shared world model presupposes that similarity stems from the content of the world, and this presupposition cannot be tested without measuring which content the similarity comes from. This study asks exactly this question: what do converging representations share?

Answering it requires two things: a precise definition of ``shared content'' and a measurement method that apportions alignment among content types. Here the definition rests on the channel theory of \citet{barwise1997}. The theory gives a logical rather than probabilistic answer to the question of how the state of one system carries information about another, and it rests on the principle that information flows only between parts that belong to the same connection. The concepts of the Platonic debate find natural counterparts in this language. The world is the core of a channel, and each model is a component connected to this core by an infomorphism. Lossy observation is the inexpressibility of world types that take different values on connections yielding the same observation. Many-to-many matching is the connection structure of the core. In this framework, the content that two models can share is bounded by the content visible in both observations (Proposition~\ref{onr:gorunurluk}), whereas the decodability of a content from both models is not sufficient for it to appear in alignment (Proposition~\ref{onr:benzerlik}).

For measurement, a method is proposed that decomposes alignment at the input rather than inside the model. The image is held fixed; content types (such as color, size and position, or object nouns, actions and spatial expressions) are removed from the caption one at a time and in every combination; and the response of alignment to these removals is apportioned among content types with Shapley values \citep{shapley1953}. On controlled data, the effect of this removal is known exactly: once a type is removed from the caption, two scenes that differ only in that type receive literally identical captions, and by an impossibility certificate derived in the channel framework (Proposition~\ref{onr:sertifika}) the text side cannot express that type in any way. The method thus yields a decomposition whose interventions have a meaning known independently of the model, without any assumption about the internal structure of the models.

The method was applied first to CLEVR-like scenes rendered with Blender and then to the natural images and captions of COCO, between separately trained DINOv2 vision models and Qwen2.5 language models. All hypotheses and decision rules were registered before the test computations. Four findings stand out. First, the observed alignment does not arise from the two models relying on a shared shortcut. Second, alignment is carried by a narrow slice of content: in controlled scenes, object size is the only one of the six content types that raises alignment above the caption skeleton, and in natural data object nouns carry 71\% of the gain over the skeleton. Third, decodability does not imply sharing: although color is decoded with high accuracy in both modalities, it does not contribute to the alignment of separately trained models, whereas it does in the jointly trained SigLIP. In natural data, the small contribution of color words does not come from seeing the color in the image and remains unchanged when the image is converted to grayscale. Fourth, the length and form of the caption affect alignment independently of content. In controlled scenes, the apparent penalty of position phrases largely stems from this form effect. In the intermediate layers of the language model, almost all of the representational variance concentrates in a few dimensions that track caption length.

The contributions of this study are as follows:
\begin{enumerate}
\item A formal foundation for the debate on the Platonic Representation Hypothesis is provided through channel theory: models are defined as components connected to a common core by infomorphisms, and the impossibility certificate, the co-visibility bound and the gap between similarity and content are stated as propositions. This is the first known use of channel theory in the context of representation learning and the Platonic debate.
\item A method is proposed that decomposes alignment into content types on the basis of input-level removal and exact Shapley computation. On controlled data, every intervention of the method is verified by the channel certificate.
\item Preregistered experiments measure, on controlled and natural data, which content the alignment between separately trained vision and language models comes from. Hypotheses that were supported and those that were decided against are reported together.
\item Two methodological pitfalls in alignment measurement are documented: the effect of caption length and form, and length-dependent dimensions in the intermediate layers of language models. In addition, the reliability correction of the author's earlier study \citep{kutlu2026lossy} is replicated on COCO, and object nouns, the main shared content, are shown to be also the main source of consistency among the captions of the same image.
\end{enumerate}

\section{Related work}\label{sec:ilgili}

\paragraph{The Platonic hypothesis and its critiques}
\citet{huh2024platonic} used the mutual $k$-nearest-neighbor measure to show that the representations of models trained with different architectures, objectives and modalities converge as a function of capability, and argued that this convergence moves toward a shared statistical model of reality. The criticisms directed at this claim mainly concern measurement. \citet{groger2026aristotelian} showed that similarity measures take positive values that depend on dimensionality and sample size even for independent representations, and proposed a permutation-based calibration; having found that only local neighborhood relations are preserved across modalities after calibration, the authors proposed an Aristotelian hypothesis that restricts convergence to these relations. \citet{koepke2026cave} showed that cross-modal neighborhood agreement falls rapidly as the gallery grows, and that the agreement that remains reflects coarse semantic overlap rather than fine structure. \citet{you2026structure} separated relational structure from metric geometry and argued that it is the former that converges, while \citet{shi2026lattice} argued that these views can be placed within a single lattice of measures. \citet{tjandrasuwita2025emergence} showed that the emergence of alignment depends on the similarity between modalities and on the balance between redundant and unique information, and that the relation between alignment and performance is not universal. Whether vision and language encoders represent a similar world \citep{maniparambil2024vision} and whether image representations can be transferred to a language model through a linear map \citep{merullo2023linearly} approach the same question from other angles. On the theoretical front, \citet{balestriero2026platonic} proved that JEPAs trained on two observations of a common scene learn the same representation up to a rotation, and \citet{li2026samestate} showed that this result becomes vacuous under same-state pairs. What these studies have in common is that the object of comparison is the geometry or structure of the representation. No study was found that directly measures which world content the similarity comes from.

\paragraph{Comparing representations and measurement pitfalls}
Representational similarity analysis \citep{kriegeskorte2008rsa}, methods based on canonical correlation \citep{raghu2017svcca} and centered kernel alignment (CKA) \citep{kornblith2019similarity} are widely used to quantify representational similarity. All of these measures are sensitive to the global variance structure of the representation space. \citet{timkey2021rogue} showed that a few rogue dimensions dominate similarity measurements in language models, and \citet{sun2024massive} that massive activations, largely independent of the input, arise in specific dimensions of the intermediate layers of large language models. These findings imply that, in sentence representations obtained by mean pooling, similarity may reflect formal properties rather than meaning. The findings of the present study show that this risk materializes concretely in cross-modal alignment measurements as well.

\paragraph{The content of representations}
Which information a representation carries is usually tested with probes \citep{belinkov2022probing}; control tasks have been proposed to limit the information contributed by the probe's own capacity \citep{hewitt2019control}. Decodability, however, does not show that the information is used by the model; interventional methods that remove information from the representation and measure the effect on behavior have therefore been developed \citep{elazar2021amnesic}. The literature on shortcut learning has shown in detail that deep networks can rely on cues that covary with the true feature instead of the feature itself \citep{geirhos2020shortcut}. Imbalances among content types in vision--language models are also well known: models trained with contrastive learning can be insensitive to word order and attribute--object bindings, behaving almost like a bag of words \citep{yuksekgonul2023bags,thrush2022winoground}. The concept spaces of separately trained language and vision models have been shown to be partially isomorphic \citep{li2024share}, and contextual language representations to share common ground with visual representations \citep{ilharco2021probing}. Language models are also known to partially encode the perceptual structure of color space \citep{abdou2021color}. These studies ask what individual models encode or which mappings can be established between two spaces. The question of the present study is different: which content \emph{jointly} determines the neighborhood structure of two representation spaces?

\paragraph{Removal-based attribution}
The Shapley value \citep{shapley1953} is the unique rule that distributes the total payoff of a game among the players while jointly satisfying the axioms of efficiency, symmetry, null player and additivity, and it is widely used in machine learning to attribute model predictions to input features \citep{lundberg2017unified}. \citet{covert2021explaining} unified the common structure of these methods in terms of how features are removed, which model behavior is explained and how effects are summarized. The use made of it here departs from this framework in two respects. The explained quantity is not the prediction of a single model but a set-level alignment between the representations of two models. Removal is performed not by substituting a mean or random value for a feature, but by deleting a part of the input whose meaning is known; on controlled data, a certificate can show that this deletion removes the content from the text side with certainty.

\paragraph{Channel theory}
\citet{barwise1997} developed a qualitative theory of information flow in terms of classifications, infomorphisms, channels and local logics. The theory moves Dretske's \citeyearpar{dretske1981} conception of informational content from a probabilistic to a logical footing and models exceptions explicitly through normal tokens. Its applications lie mainly in knowledge representation, for example in ontology mapping \citep{kalfoglou2003ifmap}. No study was found that uses the theory in representation learning or in the Platonic debate. \citet{landau2026representation}, who bring Dretske and the disjunction problem into the debate, do not refer to the Barwise--Seligman framework either.

\paragraph{Observation noise and reliability}
The author's earlier study \citep{kutlu2026lossy} treated multiple observations of the same scene as repeated measurements and factored the observed linear CKA into the alignment between scene-conditional mean representations (CKA$^*$) and the product of the reliability factors of the modalities. This decomposition, a kernel-based generalization of Spearman's \citeyearpar{spearman1904} correction for attenuation, is estimated with unbiased HSIC U-statistics \citep{song2012feature} and a scene-level weighted bootstrap. In two studies conducted on COCO and MSR-VTT with analysis plans locked in advance, the prediction built from only two captions matched the alignment observed with averages of 6, 12 and 18 captions on MSR-VTT to within an error of at most 0.004, and a sentence encoder with 22 million parameters, which led all 7-billion-parameter models in the raw measurement, fell behind the Pythia family on MSR-VTT after correction. Convergence comparisons that ignore observation reliability can therefore be misleading. That study asked how much alignment weakens under repeated observations; the present study asks which content the measured alignment comes from. The two questions complement each other and meet on the same data in Section~\ref{sec:coco}.

\section{Theoretical framework}\label{sec:kuram}

The aim of this section is to give a measurable meaning to the statement ``two models share the same content.'' The information-flow theory of \citet{barwise1997} is used for this purpose. The suitability of the theory for this question is no accident: the starting question of the book is how the state of one system carries information about another, and its answer is built on classifications connected to one another by channels. The models of the Platonic debate, as components that classify the same world through different observations, fit directly into this picture.

\paragraph{Classification, infomorphism, channel}
A classification $A$ consists of a set of tokens $\tok(A)$, a set of types $\typ(A)$ and a relation $\models_A$ between them; $a \models_A \alpha$ is read ``$a$ is of type $\alpha$.'' An infomorphism $f = (f^\wedge, f^\vee)$ from $A$ to $C$ carries types forward and tokens backward and satisfies the fundamental property
\begin{equation}
f^{\vee}(c) \models_A \alpha \iff c \models_C f^{\wedge}(\alpha)
\label{eq:temel}
\end{equation}
for every $c \in \tok(C)$ and $\alpha \in \typ(A)$.
A family of infomorphisms into a common core is called a channel. The tokens of the core are connections, and by the basic principle of the theory information flows only between parts that belong to the same connection.

\paragraph{Channel setup}
The tokens of the core $W$ are connections: a record of the match between a scene, an image of that scene and a caption of it. The five captions of an image are five separate connections; the many-to-many matching of natural data is thereby written directly into the core. The types of $W$ are world properties: attributes in the CLEVR scene graph or COCO objects. Each model $m$ defines a component $R_m$ whose tokens are representation vectors and whose types form a chosen family $\T_m$ (linear half-spaces, neighborhood balls, etc.). The model is connected to the world by an infomorphism. In the token direction, a connection is first observed ($o_m$) and then encoded ($\psi_m$), which gives its representation $z_m(c)$; in the type direction, a representation type is mapped to the connections that satisfy it:
\begin{equation}
\begin{aligned}
z_m(c) = f_m^{\vee}(c) &= \psi_m\big(o_m(c)\big),\\
c \models_W f_m^{\wedge}(\tau) &\iff \psi_m\big(o_m(c)\big) \in \tau .
\end{aligned}
\end{equation}
The fundamental property holds by construction in this setup; the setup alone therefore proves nothing. Empirical content comes from the step that tests on which connections a valid constraint holds between a world type $P$, defined independently of the model, and a pulled-back model type. For this purpose, a set of normal connections $N$ is fixed before the model outputs are inspected: valid scene graphs, correct image--text matches and predetermined intervention conditions. Connections on which the model errs remain in $N$ and count as constraint violations; excluding incompatible connections afterwards would make the analysis circular. This is a measurable adaptation of the theory's notion of normal tokens.

\begin{tanim}[Content set and visibility]
A world type $P$ is expressible by $m$ if, on $N$, it selects the same connections as some $f_m^{\wedge}(\tau)$ with $\tau \in \T_m$. The set of such types is the content set $\C(m)$ of $m$. The set of world types that an observation $o$ determines on $N$, that is, those that do not vary across normal connections yielding the same observation, is denoted by $\V(o)$.
\end{tanim}

The relation between models can be written in the theory's own language as a factorization: if $m'$ covers $m$ with respect to $\T_m$, then $f_{m'} \circ g = f_m$ on normal connections for some infomorphism $g\colon R_m \rightleftarrows R_{m'}$, that is, the link of $m$ to the world passes through $m'$. Three elementary consequences of this setup are used in this study. The first bounds how well one model can cover a type of another; the second and third relate content to representational similarity and to what the observations make visible.

\begin{onerme}[Impossibility certificate]\label{onr:sertifika}
Let $c$ and $d$ be two normal connections and $\tau$ a source type. If $z_{m'}(c) = z_{m'}(d)$ for a receiver model $m'$, then every rule of $m'$ that imitates $\tau$ makes the same decision on $c$ and $d$. If $c_j^0, c_j^1$ $(j=1,\dots,M)$ are disjoint pairs that share the receiver's observation, then, with equally weighted pairs, the disagreement error of every imitation rule cannot fall below the floor
\begin{equation}
L_\tau = \frac{1}{2M} \sum_{j=1}^{M} \mathbb{1}\{\tau(c_j^0) \neq \tau(c_j^1)\}.
\label{eq:sertifika}
\end{equation}
\end{onerme}
\begin{proof}
In each pair the receiver sees a single input and therefore makes a single decision. In every pair where the source type takes different values on the two connections, this decision is wrong on at least one connection; with equal weights this gives an error of at least $1/2$ per pair, and (\ref{eq:sertifika}) in total.
\end{proof}
For a real world type $P$, the floor is $0.5$ if the pairs differ only with respect to $P$. The value of the certificate lies in showing that a model \emph{cannot} read a content without training the model and without inspecting the model itself. The content decomposition defined below rests on this property: once a content type is removed from the caption, two scenes that differ only in that type receive literally identical captions, and the text side is certain to be unable to express that type.

\begin{onerme}[Similarity is neither necessary nor sufficient for content]\label{onr:benzerlik}
There exist pairs of representations whose mutual kNN agreement is perfect but whose content sets differ, and pairs whose content sets are identical but whose mutual kNN agreement falls to chance level.
\end{onerme}
\begin{proof}
The embeddings $x_i = i$ on the line and $x'_i = (i, \varepsilon(-1)^i)$ in the plane have the same $k=2$ nearest neighbors for $\varepsilon < \sqrt{3}/2$; the type ``$i$ is odd,'' however, is expressed by a half-space only in the second embedding. Conversely, two embeddings that carry $P$ in the first coordinate and mutually independent noise in the remaining coordinates express $P$ in the same way; as the noise scale grows, the neighborhoods are determined by the noise, and the expected overlap approaches $k/(n-1)$, the expected overlap of two independent neighborhoods on $n$ samples.
\end{proof}
The second half of Proposition~\ref{onr:benzerlik} is the formal counterpart of one of the most important empirical findings of this study: a content may be decoded almost perfectly from both models and still contribute nothing to alignment. Alignment measures quantify not \emph{what} the models represent but \emph{how} their representation spaces are organized; a content appears in alignment only when it jointly determines the neighborhood structure of both spaces.

\begin{onerme}[Co-visibility bound]\label{onr:gorunurluk}
If $P \in \C(m)$, then $P$ is a function of the observation $o_m$ on $N$. Consequently, however large the encoders become,
\begin{equation}
\C(m) \cap \C(m') \subseteq \V(o_m) \cap \V(o_{m'}).
\label{eq:gorunurluk}
\end{equation}
\end{onerme}
\begin{proof}
If $P$ selects the same connections as $f_m^{\wedge}(\tau)$ on $N$, then whether a connection $c$ satisfies $P$ depends on the condition $\psi_m(o_m(c)) \in \tau$, and hence on $o_m(c)$ alone.
\end{proof}
Proposition~\ref{onr:gorunurluk} places a theoretical ceiling on the convergence claim of the Platonic hypothesis: no amount of scale can turn content that is invisible in one of the observations into shared content. A non-injective observation does not by itself entail loss; loss arises when a world type takes different values on connections that yield the same observation. In natural data $\V(o)$ is not observed directly, but it can be shrunk by modifying the observation in a controlled way. In an image converted to grayscale, color leaves the visible content of the image side; in a caption with its color words deleted, it leaves that of the text side. Proposition~\ref{onr:gorunurluk} states that the alignment remaining after these interventions must come from content other than color, and it is the theoretical basis of the grayscale tests below.

\begin{figure*}[t]
\centering
\begin{tikzpicture}[
  font=\small, >={Stealth[length=2.2mm]},
  kutu/.style={draw, rounded corners=2pt, align=center, inner sep=4pt, minimum height=9mm},
  ok/.style={->, thick}]
  \node[kutu, minimum width=52mm, fill=gray!8] (W) at (0,0) {\textbf{Core $W$}\\ connections $c$: scene, image, caption\\ types: world properties};
  \node[kutu, minimum width=36mm] (RV) at (-4.4,-2.6) {\textbf{Vision model $R_V$}\\ $z_V(c) = \psi_V(o_V(c))$};
  \node[kutu, minimum width=36mm] (RT) at (4.4,-2.6) {\textbf{Language model $R_T$}\\ $z_T(c) = \psi_T(o_T^{S}(c))$};
  \draw[ok] (RV.north) -- node[left, xshift=-2pt] {$f_V$} (W.south west);
  \draw[ok] (RT.north) -- node[right, xshift=2pt] {$f_T$} (W.south east);
  \node[circle, draw=blue!70, fill=blue!10, fill opacity=0.6, text opacity=1, minimum size=24mm] (VV) at (-0.65,-3.1) {};
  \node[circle, draw=orange!80, fill=orange!12, fill opacity=0.6, text opacity=1, minimum size=24mm] (VT) at (0.65,-3.1) {};
  \node[font=\footnotesize] at (-1.15,-3.1) {$\V(o_V)$};
  \node[font=\footnotesize] at (1.15,-3.1) {$\V(o_T^{S})$};
  \node[font=\footnotesize, align=center] at (0,-4.75) {co-visible content\\ $\supseteq \C(V) \cap \C(T)$};
  \node[kutu, minimum width=110mm, fill=gray!8, align=left] (D) at (0,-6.35) {%
  \textbf{Decomposition.} For each $S \subseteq G$, only the content types in $S$ and the skeleton are kept in the caption;\\
  $v(S)$ = calibrated mKNN alignment \quad $\Rightarrow$ \quad Shapley contribution $\varphi_g$, \ $\sum_{g} \varphi_g = v(G) - v(\varnothing)$};
\end{tikzpicture}
\caption{Channel setup and content decomposition. The two models are connected to the common core by infomorphisms. By Proposition~\ref{onr:gorunurluk}, the content that can be shared is bounded by the intersection of the visible contents of the two observations. Removing a content type from the caption shrinks the visible content of the text observation; the response of alignment to these interventions is apportioned among content types with Shapley values.}
\label{fig:kanal}
\end{figure*}
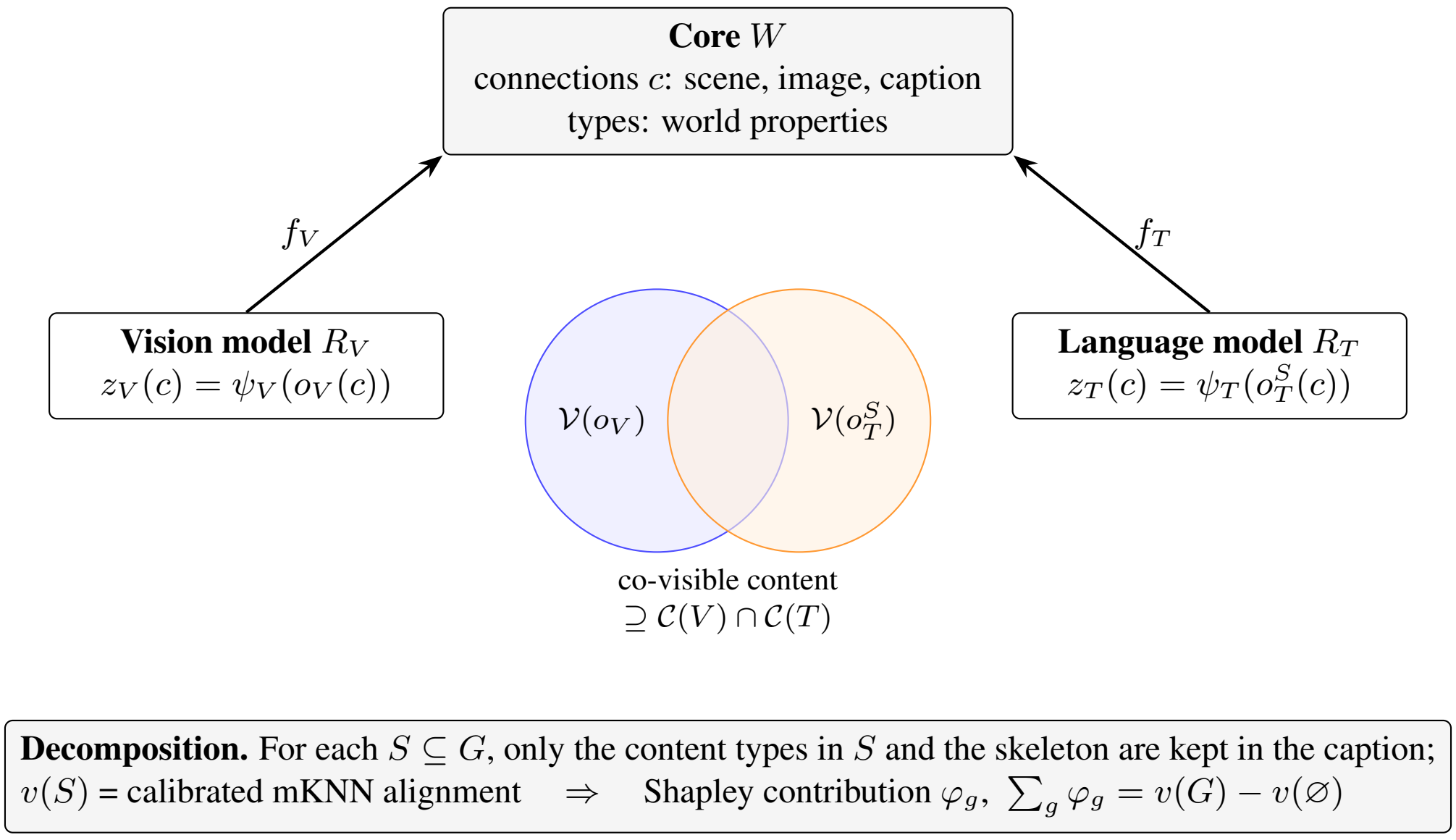

\section{Method: decomposing alignment into content types}\label{sec:yontem}

The idea of the method is simple. Alignment is not sought inside the models; the intervention is made on the input instead: the image is held fixed, content types are removed from the caption one at a time and in every combination, and the response of alignment to these removals is measured. When a content that the two models organize jointly is removed from the caption, alignment should drop; when a content that is not shared by the models is removed, it should stay constant or rise. This differs from methods that search for concepts in representation space in two respects: what the intervention changes is known independently of the model, and on controlled data it can be verified with the certificate of Proposition~\ref{onr:sertifika}.

\paragraph{Alignment measure}
The primary measure is permutation-calibrated mutual $k$-nearest-neighbor (mKNN) agreement \citep{huh2024platonic,groger2026aristotelian}. Image and text representations are each normalized to unit length. For each test query, the $k=10$ nearest neighbors are found separately in the two modalities within a fixed gallery, and the overlap fraction of the two neighbor sets is computed; $s$ is the mean of this fraction over queries. The null distribution is obtained by shuffling the cross-modal matching of the queries 200 times; $q_\alpha$ is the $1-\alpha$ percentile of this distribution ($\alpha = 0.05$). The calibrated value is defined as
\begin{equation}
A = \max\!\left(\frac{s - q_\alpha}{1 - q_\alpha},\ 0\right).
\end{equation}
Bootstrap intervals are computed by resampling the test queries while keeping the permutation threshold fixed (2,000 resamples, percentile intervals). Drawing the queries and the gallery from separate scene roots prevents bootstrap replicates from creating artificial shared neighbors in the gallery.

\paragraph{Decomposition}
Let $G$ be the set of content types and $S \subseteq G$ a subset. $t^S(c)$ is obtained from the caption of connection $c$ by removing the words that belong to types outside $S$; words that belong to no type remain in every subset and form the skeleton. On CLEVR the skeleton names the objects and states the number of cylinders (Figure~\ref{fig:ornek}); on COCO it consists mainly of function words such as articles, auxiliaries and conjunctions. $v(S)$ is the calibrated alignment between the image representations and the representations of $t^S$. Since $|G| = 6$, all 64 subsets are measured and the Shapley values \citep{shapley1953} are computed without approximation:
\begin{equation}
\varphi_g = \sum_{S \subseteq G \setminus \{g\}} \frac{|S|!\,(|G|-|S|-1)!}{|G|!}\,\big[v(S \cup \{g\}) - v(S)\big].
\label{eq:shapley}
\end{equation}
The Shapley values sum to the difference that the full caption makes relative to the skeleton: $\sum_g \varphi_g = v(G) - v(\varnothing)$. A negative $\varphi_g$ indicates that adding that type to the caption \emph{lowers} alignment on average. Because all subsets share the same test queries and the same bootstrap resamples, confidence intervals (CIs) for $\varphi_g$ and for differences between types are obtained directly from the same resamples.

\paragraph{Two forms of input-level removal}
On controlled data, captions are generated from the scene graph with a template, and when a type is absent from a subset, its words are deleted from the template. Two scenes that differ only in that type then receive literally identical captions; this was verified for all test roots and all 64 subsets. By Proposition~\ref{onr:sertifika}, the text side cannot express this type in any way. On natural data, word types are determined with the spaCy tagger \citep{honnibal2020spacy} and lexicons fixed in advance, and every removed word is replaced by \emph{something}. This placeholder preserves caption length; because caption length was found on CLEVR to affect alignment independently of content (Section~\ref{sec:clevr}), it is the primary form of removal on natural data. Direct deletion is reported as a robustness check. Because the same information can be inferred from other words in natural captions, this removal does not provide a certificate; the findings there are interpreted as ``the effect of input-level removal.''

\paragraph{Grayscale test}
Color can also be removed on the image side. Let $A(\text{gray}, \text{full})$ denote the alignment between grayscale images and full captions. Two differences are defined:
\begin{equation}
\begin{aligned}
D_1 &= A(\text{gray}, \text{full}) - A(\text{gray}, \text{no-color}),\\
D_2 &= A(\text{color}, \text{no-color}) - A(\text{gray}, \text{no-color}).
\end{aligned}
\end{equation}
$D_1$ is the effect of color words that have no counterpart in the image; $D_2$ is the effect of image color that has no counterpart in the text. By Proposition~\ref{onr:gorunurluk}, color cannot be shared content of the two models on a grayscale image; $D_1$ therefore measures either a \emph{non-color} contribution carried by color words or the penalty incurred by unshared content. Computing the same difference for color images and comparing the two shows whether the effect of color words depends on the actual color in the image.

\paragraph{Decodability}
The decodability of a content from a model is measured by the test-split balanced accuracy of linear probes trained in a 256-dimensional PCA space on the training split, with regularization selected on the validation split. The value is corrected for chance as $(\mathrm{BA} - 1/K)/(1 - 1/K)$, where $K$ is the number of classes. Linear probes are used to keep decodability close to the representation's own structure and to limit the information contributed by the capacity of the probe \citep{hewitt2019control}.

\paragraph{Preregistration and decision rules}
In each experimental round, the hypotheses, decision rules, primary model pair, thresholds and values set on the validation split were written to a time-stamped file before the test computations; from the second round onward, the SHA-256 digest of the file was also recorded in the results file. These records are kept with the code rather than in a third-party registry; the digests match the files after line endings are converted to Unix format. The alignment floor was defined as $\max(0.05,\ 0.5 \times \text{validation alignment})$ and the equivalence margin as $0.25 \times \text{validation alignment}$. A hypothesis was decided as supported if its CI fell entirely inside the predefined region, against if it fell entirely outside, and inconclusive otherwise \citep{lakens2017equivalence}. All preregistered decisions are collected in Table~\ref{tab:kararlar}. Tests designed after the results were seen are marked separately in the text as ``additional analysis'' or ``descriptive.''

\paragraph{Models}
All models are frozen (Table~\ref{tab:modeller}). Four sizes of DINOv2 \citep{oquab2024dinov2} were used on the vision side and three sizes of Qwen2.5 \citep{qwen2024} on the language side; these two families were trained separately, without seeing any cross-modal pairing. SigLIP \citep{zhai2023siglip}, whose vision and text towers were trained jointly with contrastive learning, was added as a reference pair; it does not take part in the preregistered decisions. The DINOv2 representation is the concatenation of the class token and the mean patch token in the last layer; the language model representation is the mask-weighted mean in the middle layer. The primary pair is DINOv2-large with Qwen2.5-1.5B. All computations were run on a single GPU with 8 GB of memory.

\begin{table*}[t]
\centering
\caption{Models, features and data. All models are frozen; no model was trained for this study.}
\label{tab:modeller}
\small
\begin{tabular}{@{}>{\raggedright\arraybackslash}p{0.2\linewidth}>{\raggedright\arraybackslash}p{0.42\linewidth}>{\raggedright\arraybackslash}p{0.3\linewidth}@{}}
\toprule
 & Model and representation & Used in \\
\midrule
Vision & DINOv2-small, -base, -large, -giant; last layer, CLS token concatenated with mean patch token & round 2 onward (round 1: -base only, CLS) \\
 & SigLIP-base/16-224 vision tower, pooled output & round 2 onward (reference pair) \\
Language & Qwen2.5-0.5B, -1.5B, -3B; middle layer, masked mean & round 2 onward (round 1: 0.5B only) \\
 & Qwen2.5-1.5B, last layer & round 4b (additional analysis) \\
 & SigLIP-base/16-224 text tower & round 2 onward (reference pair) \\
\midrule
CLEVR-like & Blender 4.2 (Cycles, 320$\times$320); root scenes: train 400, validation 150, gallery 200, test 300 & rounds 1--3c \\
COCO 2017 & validation set, 5,000 images; train 30\%, validation 10\%, gallery 20\%, test 40\% & rounds 4 and 4b \\
\bottomrule
\end{tabular}
\end{table*}

\section{Controlled experiments: CLEVR}\label{sec:clevr}

\begin{figure*}[t]
\centering
\includegraphics[width=\linewidth]{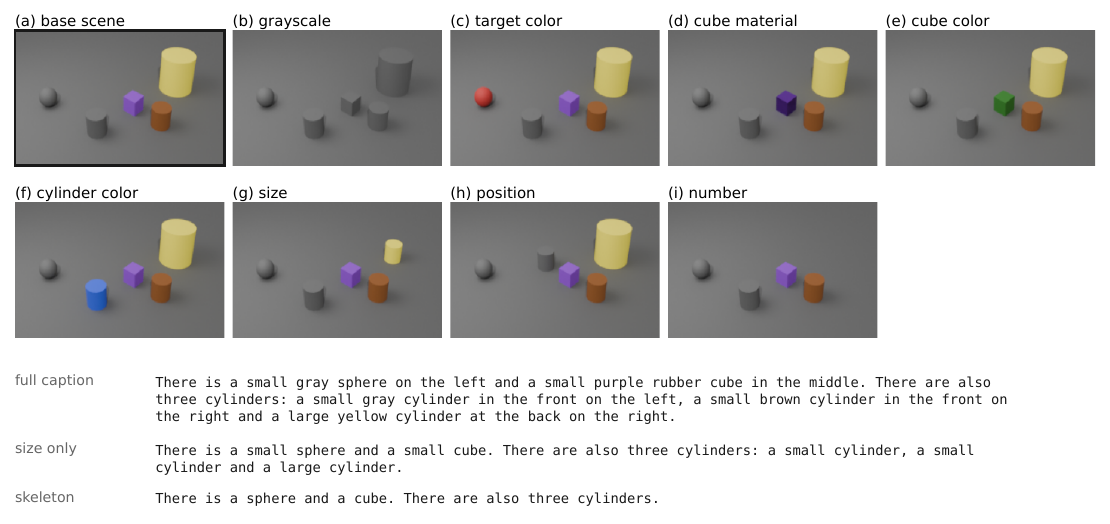}
\caption{A test root and its interventions. (a) Base scene; (b) grayscale version used in the color test; (c)--(i) counterfactual worlds that change only the indicated content type. The bottom rows show the full caption of the base scene, the caption that keeps only the size group, and the skeleton. When a type is absent from the caption, two scenes that differ in that type receive literally identical captions.}
\label{fig:ornek}
\end{figure*}

\paragraph{Scenes}
Following the object, color and material definitions of the CLEVR generation pipeline \citep{johnson2017clevr}, 1,050 scene roots were rendered with Blender 4.2 (train 400, validation 150, gallery 200, test 300). Each scene contains a target sphere, a cue cube and one to three cylinders. The world property $P$ is that the target sphere is red, and the cue $S$ is that the cube is metal. The four $(P, S)$ combinations of each root are rendered with the same camera, lighting and layout; all variants of a root lie in the same split. Captions are generated from the scene graph with a single template (Figure~\ref{fig:ornek}).

\paragraph{Shared-shortcut test}
The first two rounds asked the following question: could high alignment arise because both models use a cue that covaries with the real property rather than the property itself? Probes were trained on data in which the proportion of $P = S$ was 90\% and then held fixed; this proportion was lowered to 50\% while the test roots stayed the same. A shared shortcut requires both an increase in $P$ error in both modalities and joint flips to error of the two probes on the same scenes. In the first round (DINOv2-base with Qwen2.5-0.5B), the balanced error rate (BER) of the visual probe increased by only 0.027 [0.010; 0.045] and that of the text probe by 0.007; the joint-flip difference $D_J$ was zero. Alignment was above the floor in both conditions (0.089 and 0.090) and did not drop. Because red appeared only on the sphere, this setting was too easy. In the second round, reading $P$ was made harder by adding a red cylinder to the scene (Z1) and by swapping colors among objects (Z2). The visual probes of the two DINOv2 pairs partly turned to the shortcut at Z1 (BER increase 0.11--0.12). For the primary pair at the hardest level (Z2), the increase was 0.083 [0.054; 0.115]; its point estimate stayed below the predefined threshold of 0.10, so the stopping rule applied, and because the interval contains the threshold, H1 is inconclusive at this level. On the text side, the BER increase never exceeded 0.017 at any level, and joint flips remained near zero ($D_J \le 0.01$) for all three model pairs and all three levels. In the missing-caption condition the certificate held in every case: the error of the text side in imitating the visual $P$ type was above the lower bound given by (\ref{eq:sertifika}). Because the text probes did not turn to the cue and the two probes did not flip to error together, the observed alignment cannot be attributed to a shared shortcut. This leaves the main question open: which content does the alignment come from?

\begin{figure*}[t]
\centering
\includegraphics[width=\linewidth]{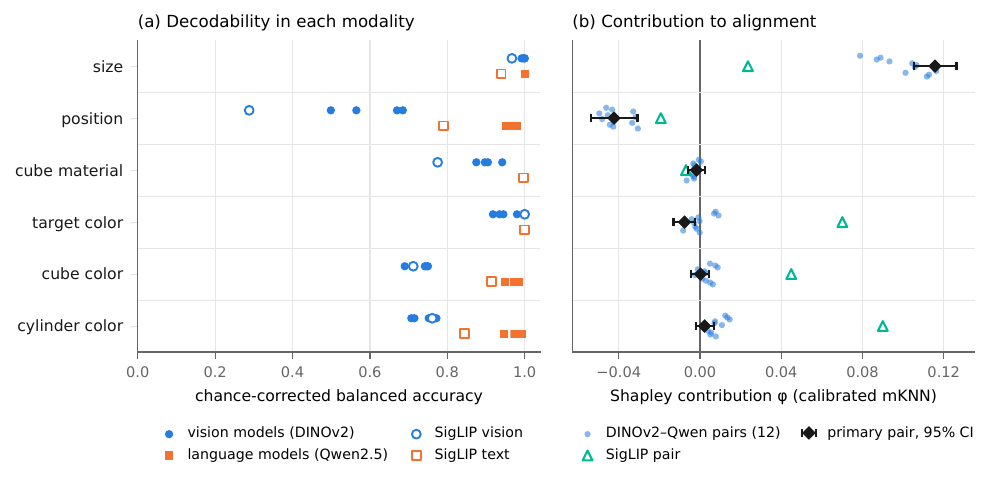}
\caption{Decodability and contribution to alignment on CLEVR. (a) Linear decodability of each content type from vision (upper row) and language (lower row) models. (b) Shapley contribution of the same types to calibrated mKNN alignment; dots show the 12 DINOv2--Qwen pairs, the diamond the primary pair with its 95\% CI, and the triangle the SigLIP pair. Although colors are decoded with high accuracy from both modalities, they do not contribute to alignment in the DINOv2--Qwen pairs.}
\label{fig:clevr}
\end{figure*}

\paragraph{Content decomposition}
In the third round, the content of the caption was divided into six groups: target color, cube material, cube color, cylinder colors, sizes and positions. The preregistration contained three hypotheses: that the caption skeleton alone yields alignment above the floor (H-A), that keeping in the text a color removed from the image does not affect alignment (H-B), and that the total contribution of size and position exceeds that of the four attribute groups (H-C). For the primary pair, alignment was 0.140 with the full caption and 0.074 [0.062; 0.087] with the skeleton; since the floor of 0.068 lies inside the CI, H-A is inconclusive. Because the skeleton differs across scenes only in the number of cylinders, this skeleton alignment reflects that number, a content visible in both observations. Among the six groups, the Shapley decomposition showed that a single content type is decisive: the contribution of size was $+0.116$ [0.105; 0.126] and that of position $-0.042$ [$-0.054$; $-0.031$], while each of the four attribute groups stayed within $\pm 0.008$. H-C was supported ($\Delta\varphi = +0.080$ [0.062; 0.099]). The pattern is the same in all 12 DINOv2--Qwen pairs: size is the largest contribution in every pair (0.079--0.116), and position is negative in every pair (Figure~\ref{fig:clevr}b).

Figure~\ref{fig:clevr} shows why this result is surprising. Colors are decoded with high accuracy from both modalities: at 0.95--1.00 by the language models and at 0.69--0.98 by the vision models. Color is thus largely expressible by both models and visible in both observations, yet it does not contribute to alignment. Size, by contrast, is decoded just as well (0.99--1.00 in both modalities) and is the only group that raises alignment. This is the situation anticipated by Proposition~\ref{onr:benzerlik}: decodability does not mean that a content jointly determines the neighborhood structure of the two representation spaces. Counterfactual sensitivity points to the image-side source of this difference: changing the size of an object shifts the DINOv2 representation by 0.26--0.29 of the typical distance between two scenes, whereas changing a color shifts it by only 0.05--0.11. The picture is different for SigLIP, trained jointly with contrastive learning: the contributions of the color groups range from 0.045 to 0.090 and exceed that of size. This contrast suggests that whether color can be shared content depends on the models being trained jointly.

\paragraph{Grayscale test}
For the primary pair, $D_1 = -0.026$ [$-0.036$; $-0.016$] and $D_2 = +0.003$ [$-0.010$; 0.017]. Because the CI of $D_1$ crosses the equivalence margin ($\pm 0.034$), the preregistered H-B decision is inconclusive; for material, both differences stayed within the margin (Table~\ref{tab:kararlar}).\footnote{Some of the gray and rubber versions used in this test had been rendered with a different base world in a short trial run before preregistration (32 of 650 roots). These images were re-rendered and the test was recomputed; the decisions did not change. Table~\ref{tab:kararlar} reports the corrected values.} The descriptive picture, however, is clear. $D_1$ is negative in 13 of 13 pairs (between $-0.017$ and $-0.038$; $-0.115$ for SigLIP). The effect of the same color words on the color image, by contrast, is around zero in the DINOv2--Qwen pairs (between $-0.020$ and $+0.012$) and is less negative than on the grayscale image in all 12 pairs (Figure~\ref{fig:renk}a). Moreover, $D_2$ is negative in 11 of the 12 DINOv2--Qwen pairs: color present only in the image also lowers alignment. Color on CLEVR therefore paints a consistent picture: it contributes nothing when present on both sides and lowers alignment when present on only one.

\paragraph{Robustness}
Whether these patterns depend on measurement choices and on the template was tested in a separately registered round designed after the results were seen. Size remained the largest contribution in all seven variants (the base analysis, $k = 5$ and $20$, the last-layer mean, the last token, and two filler forms). The total of the color groups also stayed within the equivalence margin in all of them. The position penalty, however, pointed to an unexpected source. Position phrases consist of three or six words. When every position phrase was replaced by the same contentless filler (\emph{of some kind}), the contribution of position rose to $+0.002$ and the penalty vanished. When every phrase was replaced by a contentless filler of the same length, the penalty grew ($-0.057$). The real phrase is better than the length-matched filler ($\Delta = +0.014$ [0.007; 0.022]). The penalty thus stems less from position content than from the phrases changing the length and form of the caption; with the constant filler, the alignment of the full caption rises from 0.138 to 0.221. The same pattern was observed in all 13 pairs. This finding is the reason the placeholder was chosen as the primary form of removal on natural data.

\section{Natural data: COCO}\label{sec:coco}

\paragraph{Data and hypotheses}
The 5,000 images of the COCO 2017 validation set \citep{lin2014coco} were split into training (30\%), validation (10\%), gallery (20\%) and test (40\%) partitions. For each image the caption with the smallest identifier was used; the second caption serves as a robustness check. Words were divided into six classes: colors, numbers and quantity words, and spatial expressions (by lexicon), and object nouns, actions and other attributes (by part-of-speech tag). Every caption contains an object noun (3.5 per caption on average); actions appear in 78\%, spatial expressions in 75\%, attributes in 40\%, colors in 19\% and numbers in 17\% of the captions. The patterns that had remained descriptive on CLEVR were turned into four hypotheses and registered before the test computations: that color words lower alignment on grayscale images (C1, $D_1 < 0$), that the color contribution is negligible (C2), that object nouns make the largest contribution (C3), and that spatial expressions lower alignment (C4). A secondary hypothesis (C5) aimed to isolate the source of the spatial penalty with the reliability correction of \citet{kutlu2026lossy}.

\begin{figure*}[t]
\centering
\includegraphics[width=\linewidth]{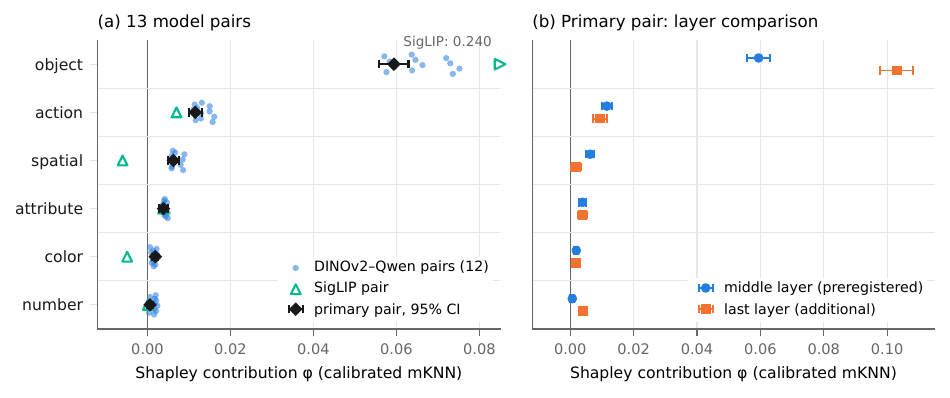}
\caption{Shapley contributions of word classes to alignment on COCO. (a) 13 model pairs; the diamond shows the primary pair with its 95\% CI. The object contribution of SigLIP lies off the axis. (b) Middle (preregistered) and last (additional analysis) layer of the language model for the primary pair.}
\label{fig:coco}
\end{figure*}

\paragraph{Findings}
For the primary pair, alignment is 0.091 with the full caption and 0.007 with the skeleton: on COCO, 92\% of the alignment comes from the six content classes. Object nouns carry 71\% of this difference ($\varphi = +0.059$ [0.056; 0.063]), followed by actions ($+0.012$), spatial expressions ($+0.006$), attributes ($+0.004$), colors ($+0.002$) and numbers ($+0.001$). C3 was supported: the CI of the difference between object nouns and the second-largest contribution is [0.044; 0.051]. C2 was supported: the CI of the color contribution, [0.001; 0.003], lies within the margin of $\pm 0.021$. C4 was decided against: the contribution of spatial expressions is small but positive ([0.005; 0.008]); it is zero under direct deletion and negative in no variant. C1 was also decided against: on grayscale images, color words did not lower alignment but raised it slightly ($D_1 = +0.004$ [0.002; 0.006]). In all 12 DINOv2--Qwen pairs and in every robustness variant, object nouns make the largest contribution and actions the second largest (Figure~\ref{fig:coco}, Table~\ref{tab:saglamlik}). In the SigLIP pair, alignment is two to three times that of the DINOv2--Qwen pairs (0.252), and the entire gain over the skeleton comes from object nouns; the contributions of the color and spatial classes are negative.

\begin{table*}[t]
\centering
\caption{Robustness checks for the primary pair on COCO: calibrated mKNN with full and skeleton captions, and Shapley contributions of word classes (95\% CI). C2 and C3 are supported in every row; the spatial contribution is negative in none.}
\label{tab:saglamlik}
\footnotesize
\setlength{\tabcolsep}{4pt}
\begin{tabular}{@{}lccccc@{}}
\toprule
 & $A_\text{full}$ & $A_\text{skel}$ & $\varphi_\text{object}$ & $\varphi_\text{spatial}$ & $\varphi_\text{color}$ \\
\midrule
primary (placeholder, $k=10$) & 0.091 & 0.007 & 0.059 {\scriptsize [0.056;\,0.063]} & 0.006 {\scriptsize [0.005;\,0.008]} & 0.002 {\scriptsize [0.001;\,0.003]} \\
direct deletion & 0.091 & 0.010 & 0.072 {\scriptsize [0.068;\,0.076]} & 0.000 {\scriptsize [$-$0.001;\,0.001]} & $-$0.001 {\scriptsize [$-$0.002;\,$-$0.000]} \\
$k=5$ & 0.067 & 0.007 & 0.044 {\scriptsize [0.041;\,0.048]} & 0.005 {\scriptsize [0.003;\,0.006]} & 0.001 {\scriptsize [0.000;\,0.002]} \\
$k=20$ & 0.110 & 0.010 & 0.070 {\scriptsize [0.067;\,0.074]} & 0.008 {\scriptsize [0.007;\,0.009]} & 0.002 {\scriptsize [0.002;\,0.003]} \\
second caption & 0.081 & 0.003 & 0.056 {\scriptsize [0.053;\,0.060]} & 0.006 {\scriptsize [0.005;\,0.007]} & 0.001 {\scriptsize [0.001;\,0.002]} \\
\midrule
last layer$^\ddagger$ & 0.135 & 0.011 & 0.103 {\scriptsize [0.098;\,0.108]} & 0.002 {\scriptsize [0.000;\,0.003]} & 0.002 {\scriptsize [0.001;\,0.003]} \\
\bottomrule
\end{tabular}
\par\smallskip\footnotesize $^\ddagger$Qwen2.5-1.5B last layer; analysis added after preregistration.
\end{table*}

\begin{figure*}[t]
\centering
\includegraphics[width=\linewidth]{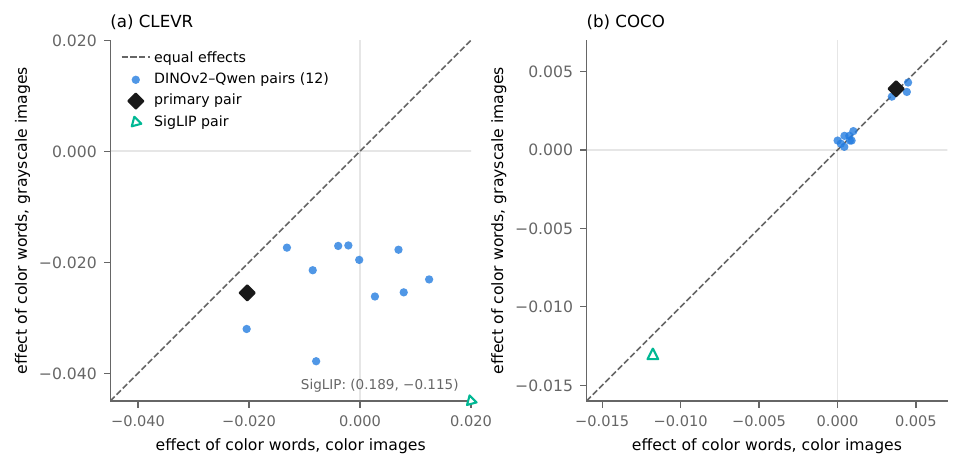}
\caption{Effect of color words on color and grayscale images. The horizontal axis is $A(\text{color}, \text{full}) - A(\text{color}, \text{no-color})$ and the vertical axis is $D_1 = A(\text{gray}, \text{full}) - A(\text{gray}, \text{no-color})$. (a) On CLEVR, all 12 DINOv2--Qwen pairs lie below the diagonal: color words lower alignment when the image has no color. (b) On COCO, all 13 pairs lie on the diagonal: the effect of color words does not depend on the color in the image.}
\label{fig:renk}
\end{figure*}

The two outcomes decided against show that two assumptions carried over from CLEVR do not hold on natural data. The more important finding behind C1 is that the effect of color words does not depend on whether the image is in color or grayscale (Figure~\ref{fig:renk}b). For the primary pair, color words contribute $+0.0037$ on the color image and $+0.0039$ on the grayscale image; across the 13 pairs, the difference between the two values is at most 0.0012. By Proposition~\ref{onr:gorunurluk}, color cannot be shared content on a grayscale image; since the contribution does not change on the color image either, the small contribution of color words on COCO does not come from seeing the color in the image. In natural captions, color covaries strongly with the object, and color words therefore carry information about content that remains visible in grayscale as well. On CLEVR, where color is assigned independently of the object, no such channel exists, and the effect of color words depends on the color in the image. A similar explanation holds for C4. Spatial words in COCO, such as \emph{in} and \emph{on}, typically report relations between objects rather than position in the image, while the horizontal position of the largest object is poorly decoded from both modalities (image 0.10, text 0.06). Since no content is represented strongly on one side and weakly on the other, no penalty arises either.

\paragraph{Layer and reliability}
The reliability analysis (C5) uncovered a methodological problem. In the middle layer, raw linear CKA was 0.003 and the corrected CKA$^*$ 0.046. In the results reported in the author's earlier COCO study \citep{kutlu2026lossy}, however, raw CKA for the same model pair is roughly a hundred times larger; the layer-selection rule of that study had selected the last layer. In the middle layer of Qwen2.5-1.5B, 91\% of the variance of the text representations is concentrated in five dimensions, and the largest dimension tracks caption length (Table~\ref{tab:katman}). These massive activations \citep{sun2024massive} and rogue dimensions \citep{timkey2021rogue} in the intermediate layers of language models tie variance-based measures to formal properties such as length; dimension-wise standardization raises CKA$^*$ from 0.046 to 0.424. The primary pair was therefore recomputed at the last layer in an analysis added after preregistration that keeps the rules unchanged. At the last layer, the values that the earlier study reported for the same pair (0.293, 0.697 and 0.421) were reproduced almost exactly on the test split of the present study: with the mean patch token, raw CKA 0.296, CKA$^*$ 0.697 and $A_1$ 0.423. More importantly, all five preregistered decisions came out the same at both layers, and while mKNN alignment rose from 0.091 to 0.135, the share of object nouns rose from 71\% to 83\% (Figure~\ref{fig:coco}b). The decisions of the rank-based mKNN did not change even in the layer where the variance-based CKA collapsed. At the last layer, removing object nouns lowers CKA$^*$ by 0.28 (0.33 with the mean patch token) and the reliability factor $A_1$ by 0.25, whereas removing any other class changes $A_1$ by at most 0.03: it is largely the object nouns that also make the five captions of the same image resemble one another. Since the spatial penalty that C5 asked about did not appear on COCO, the original purpose of this analysis lapsed; at both layers the rule yielded ``spatial contribution positive in corrected alignment.''

\begin{table*}[t]
\centering
\caption{Structure of text features in the middle and last layers of Qwen2.5-1.5B, with linear CKA and the reliability correction (COCO test split, 2,000 images $\times$ 5 captions, DINOv2-large). Variance share is the share of the five highest-variance dimensions of the centered features.}
\label{tab:katman}
\small
\begin{tabular}{@{}lccc@{}}
\toprule
 & middle layer & middle, standardized & last layer \\
\midrule
variance share of five dimensions & 0.91 & -- & 0.19 \\
correlation of top dimension with 1/length & $-$0.84 & -- & $-$0.17 \\
raw CKA & 0.003 & 0.058 & 0.242 \\
CKA$^*$ & 0.046 & 0.424 & 0.569 \\
$A_1$ & 0.070 & 0.136 & 0.423 \\
calibrated mKNN, full caption & 0.091 & -- & 0.135 \\
\midrule
raw CKA / CKA$^*$ / $A_1$, mean patch token & -- & -- & 0.296 / 0.697 / 0.423 \\
\bottomrule
\end{tabular}
\end{table*}

\begin{table*}[t]
\centering
\caption{Preregistered hypotheses and decisions. Confidence intervals (CI) are 95\% percentile bootstrap intervals. The primary pair is DINOv2-base with Qwen2.5-0.5B in round 1 and DINOv2-large with Qwen2.5-1.5B in later rounds.}
\label{tab:kararlar}
\small
\begin{tabular}{@{}l>{\raggedright\arraybackslash}p{0.27\linewidth}>{\raggedright\arraybackslash}p{0.42\linewidth}>{\raggedright\arraybackslash}p{0.17\linewidth}@{}}
\toprule
Round & Hypothesis & Measurement & Decision \\
\midrule
1 & H1 shared shortcut & visual BER increase 0.027 [0.010;\,0.045], text 0.007 & against \\
 & H3 joint error flips & $D_J$ = 0.000 & against \\
\midrule
2 & H1 shared shortcut (primary pair, Z2) & visual 0.083 [0.054;\,0.115], text 0.000; threshold 0.10 & inconclusive \\
 & H3 joint error flips & $D_J$ = 0.003 [0.000;\,0.010] & against \\
\midrule
3 & H-A sufficiency of the skeleton & $A_\text{skel}$ = 0.074 [0.062;\,0.087], floor 0.068 & inconclusive \\
 & H-B color$^\dagger$ & $D_1$ = $-$0.026 [$-$0.036;\,$-$0.016], $D_2$ = $+$0.003 [$-$0.010;\,0.017] & inconclusive \\
 & H-B material$^\dagger$ & $D_1$ = $-$0.004 [$-$0.010;\,0.002], $D_2$ = $-$0.007 [$-$0.015;\,0.001] & consistent with shared content \\
 & H-C coarse content $>$ attributes & $\Delta\varphi$ = $+$0.080 [0.062;\,0.099] & supported \\
\midrule
3b & S1 primacy of size & size has the largest contribution in all seven variants, CI lower bound $>0$ & robust \\
 & S2 position, constant filler & $\Delta$ = $-$0.045 [$-$0.057;\,$-$0.033] & real phrase worse than filler \\
 & S2 position, length-matched filler & $\Delta$ = $+$0.014 [0.007;\,0.022] & real phrase better than filler \\
 & S3 sum of colors & within the margin in all seven variants & negligible \\
\midrule
4 & C1 color words on gray images & $D_1$ = $+$0.004 [0.002;\,0.006] & against \\
 & C2 negligibility of color & $\varphi$ = $+$0.002 [0.001;\,0.003], margin $\pm$\,0.021 & supported \\
 & C3 dominance of object nouns & difference [0.044;\,0.051] & supported \\
 & C4 spatial penalty & $\varphi$ = $+$0.006 [0.005;\,0.008] & against \\
 & C5 source of the spatial penalty & $\Delta\text{CKA}^* $ [0.0006;\,0.0016] & spatial contribution positive \\
\midrule
4b$^\ddagger$ & C1--C5, last layer & C1 against, C2 supported, C3 supported, C4 against; C5 spatial contribution positive & same decisions \\
\bottomrule
\end{tabular}
\par\smallskip\footnotesize $^\dagger$Recomputed with corrected neutral images (round 3c); decisions unchanged. $^\ddagger$Analysis added after preregistration; rules identical to round 4.
\end{table*}

\section{Discussion}\label{sec:tartisma}

\paragraph{What is shared?}
The most general conclusion of the findings is that the alignment between separately trained vision and language models reflects not everything the two models know about the world, but a narrow slice of it. In controlled scenes this slice is object size, together with the number of cylinders carried by the skeleton; in natural data, it is object identity. The two contents have a property in common: both are visible in both observations, and both vary in the data strongly enough to jointly determine the neighborhood structure of the two representation spaces. On CLEVR, a change of size shifts the image representation 2.4 to 5.2 times as much as a change of color; on COCO, every caption names objects (3.5 object nouns on average), and the dataset itself is organized around object categories. The shared slice is therefore not a fixed property of the models but a joint property of the models and the content distribution of the data. The same model pair aligns through size on CLEVR and through object identity on COCO. This observation places an important qualification on the phrase ``a shared model of reality'' in the Platonic hypothesis: the measured convergence is relative to the content that varies most in the evaluation data and is visible in both modalities. It is also consistent with the finding of \citet{groger2026aristotelian} that local neighborhoods are preserved; the decomposition presented here shows which content builds these neighborhoods.

\paragraph{Decodability is not sharing}
On CLEVR, color is decoded with high accuracy in both modalities but does not contribute to the alignment of separately trained models; when it is present on only one side, it lowers alignment. This is a concrete instance of the situation anticipated by Proposition~\ref{onr:benzerlik}, and it shows that the conclusion that two models ``carry the same information'' cannot be drawn from decodability. Membership of a content in the content sets of both models is necessary but not sufficient: the content must also induce a similar neighborhood order in the two representation spaces. That color does contribute in the jointly trained SigLIP suggests that this second condition depends on the training objective. Contrastive learning forces the two modalities to organize along the same content axes; separate training exerts no such pressure. This interpretation can be tested directly by comparing jointly and separately trained models on the same controlled data.

\paragraph{Good and bad views}
\citet{balestriero2026platonic} prove that separately trained JEPAs learn the same representation up to a rotation when the positive pairs consist of two distinct observations of the same scene (good views); pairs built from corrupted copies of a single observation are called bad views, and next-token prediction is placed in this class. This distinction offers a useful framework for interpreting the present findings. Both model families examined in this study are trained with bad views: DINOv2, which the authors explicitly classify as a bad-view JEPA, performs self-distillation between augmented and masked copies of the same image, and Qwen2.5 predicts the next token. That the theorem provides no convergence guarantee for these models is consistent with the observed alignment being confined to a narrow slice of content. The theorem, on the other hand, rests on the assumption that every observation determines the world state on its own, that is, that observation generation is injective; \citet{li2026samestate} further showed that, under same-state positive pairs and the hard-whitening objective, the uniqueness premise of the proof cannot be met, which leaves the theorem vacuous. When the injectivity assumption is relaxed, Proposition~\ref{onr:gorunurluk} imposes an upper bound that is independent of the objective function: shared content cannot exceed the co-visible content of the two observations. Real observations are not injective; at the last layer, the alignment observed with a single caption is only 0.42 of the scene-level alignment (Table~\ref{tab:katman}). Hence the content that JEPAs trained with good views can share is likewise bounded by the co-visible content. Testing this bound directly in a controlled setting where the visible content of the observations can be manipulated is a natural continuation of this study.

\paragraph{The effect of form}
The most unexpected result of the study is that the form of a caption can affect alignment independently of its content. On CLEVR, the penalty of position phrases grew when the phrases were replaced by a contentless filler of the same length and vanished when they were replaced by a constant filler. In the middle layer of Qwen2.5-1.5B, 91\% of the representational variance was concentrated in five dimensions that track caption length. The two findings are probably related. In language model representations obtained by mask-weighted averaging, the massive activations of a few tokens \citep{sun2024massive} are diluted as length grows, and length becomes one of the dominant axes of the representational geometry. This cannot be the only explanation, however: the position penalty persisted in the last-layer mean ($-0.031$) and in the last token ($-0.032$) as well. Rank-based mKNN is far more robust to this effect than CKA: all five preregistered decisions came out the same at the middle and last layers. Yet it is not entirely immune, since the position penalty on CLEVR was measured with mKNN. This observation has a direct implication for the literature on cross-modal alignment. Caption length varies systematically across models, datasets and caption sources; comparisons that ask whether detailed captions increase alignment \citep{koepke2026cave} may yield results that are hard to interpret unless content and length are separated. Length-preserving removal and explicit reporting of the layer choice are therefore simple but necessary precautions.

\paragraph{Relation to earlier work}
In the language of channel theory, the five captions of the same image are five distinct connections belonging to the same scene. The reliability factor of the author's earlier study \citep{kutlu2026lossy} measures how consistently these connections are represented on the text side. The two studies meet in the finding that, at the last layer, removing object nouns substantially lowers both the corrected alignment and the reliability. The content that makes different captions of the same scene resemble one another and the content that aligns that scene with its image are largely the same. Observation noise is therefore not merely a measurement problem; it also determines which content can be carried across modalities.

\paragraph{Limitations}
The findings rest on two model families: DINOv2 on the vision side and Qwen2.5 on the language side; SigLIP serves only as a reference pair. The range of scales is narrow (0.5--3 billion parameters for the language models); within this range, the size of DINOv2 did not change alignment on COCO, and how content sharing changes in larger models remains an open question. The captions are in English only. On natural data, input-level removal does not provide a certificate: the same information can be inferred from other words, and the placeholder may disrupt the syntax. That the spatial class contributes a small positive amount with the placeholder and nothing with direct deletion is an instance of this sensitivity. The preregistrations are kept not in a third-party registry but in files released with the code, whose digests are recorded in the results files. The difficulty levels of the second round did not make the two modalities equally hard: at the hardest level, the color--object binding carried pixel-level cues in the image, whereas in the text it was encoded only through word order. Finally, Shapley values average over interactions among content types. Interactions, for instance color contributing differently when it co-occurs with an object noun, require separate investigation.

\section{Conclusion}\label{sec:sonuc}

The debate on the Platonic Representation Hypothesis has so far concentrated on how similar two representations are. This study turned the question to which content the similarity comes from. Channel theory provided a precise language for this question. In this language, the content that can be shared is bounded by the co-visible content of the two observations, and decodability does not guarantee sharing. The proposed decomposition apportioned alignment among content types through input-level interventions. The preregistered experiments yielded a consistent picture: the alignment between separately trained vision and language models is carried by a narrow slice of content, and this slice depends on the content distribution of the data. Object size stands out in controlled scenes, and object identity in natural data. Color, although decodable in both modalities, is not shared by separately trained models. Formal factors such as caption length and the layer of the language model can distort this picture and must be controlled explicitly in measurement design. These results do not deny that convergence exists; they ask what converges and give a first answer: models meet not across the whole world, but in the content that is visible in both observations and varies most in the data.

\section*{CRediT authorship contribution statement}
\textbf{Fatih Kutlu:} Conceptualization, Methodology, Software, Investigation, Formal analysis, Visualization, Writing -- original draft, Writing -- review \& editing.

\section*{Declaration of competing interest}
The author declares that he has no known competing financial interests or personal relationships that could have appeared to influence the work reported in this paper.

\section*{Funding}
This research did not receive any specific grant from funding agencies in the public, commercial, or not-for-profit sectors.

\section*{Declaration of generative AI and AI-assisted technologies in the writing process}
During the preparation of this work the author used Claude (Anthropic) to assist with code and text preparation. After using this tool, the author reviewed and edited the content as needed and takes full responsibility for the content of the publication.

\section*{Data and code availability}
Scene-generation scripts, executed notebooks, preregistration files and result files are openly available at \url{https://github.com/fatihkutlu/converging-representations} and archived at \url{https://doi.org/10.5281/zenodo.24846979}.

\bibliographystyle{elsarticle-harv}
\bibliography{refs}

\begin{thebibliography}{42}
\expandafter\ifx\csname natexlab\endcsname\relax\def\natexlab#1{#1}\fi
\providecommand{\url}[1]{\texttt{#1}}
\providecommand{\href}[2]{#2}
\providecommand{\path}[1]{#1}
\providecommand{\DOIprefix}{doi:}
\providecommand{\ArXivprefix}{arXiv:}
\providecommand{\URLprefix}{URL: }
\providecommand{\Pubmedprefix}{pmid:}
\providecommand{\doi}[1]{\href{http://dx.doi.org/#1}{\path{#1}}}
\providecommand{\Pubmed}[1]{\href{pmid:#1}{\path{#1}}}
\providecommand{\bibinfo}[2]{#2}
\ifx\xfnm\relax \def\xfnm[#1]{\unskip,\space#1}\fi
\bibitem[{Abdou et~al.(2021)Abdou, Kulmizev, Hershcovich, Frank, Pavlick and
  S{\o}gaard}]{abdou2021color}
\bibinfo{author}{Abdou, M.}, \bibinfo{author}{Kulmizev, A.},
  \bibinfo{author}{Hershcovich, D.}, \bibinfo{author}{Frank, S.},
  \bibinfo{author}{Pavlick, E.}, \bibinfo{author}{S{\o}gaard, A.},
  \bibinfo{year}{2021}.
\newblock \bibinfo{title}{Can language models encode perceptual structure
  without grounding? {A} case study in color}, in:
  \bibinfo{booktitle}{Proceedings of the 25th Conference on Computational
  Natural Language Learning}, pp. \bibinfo{pages}{109--132}.
\bibitem[{Balestriero and LeCun(2026)}]{balestriero2026platonic}
\bibinfo{author}{Balestriero, R.}, \bibinfo{author}{LeCun, Y.},
  \bibinfo{year}{2026}.
\newblock \bibinfo{title}{Proving and improving the {Platonic} representation
  hypothesis with {JEPAs}}.
\newblock \href{http://arxiv.org/abs/2610.39302}{{\tt arXiv:2610.39302}}.
\bibitem[{Barwise and Seligman(1997)}]{barwise1997}
\bibinfo{author}{Barwise, J.}, \bibinfo{author}{Seligman, J.},
  \bibinfo{year}{1997}.
\newblock \bibinfo{title}{Information Flow: The Logic of Distributed Systems}.
\newblock \bibinfo{publisher}{Cambridge University Press},
  \bibinfo{address}{Cambridge}.
\bibitem[{Belinkov(2022)}]{belinkov2022probing}
\bibinfo{author}{Belinkov, Y.}, \bibinfo{year}{2022}.
\newblock \bibinfo{title}{Probing classifiers: Promises, shortcomings, and
  advances}.
\newblock \bibinfo{journal}{Computational Linguistics} \bibinfo{volume}{48},
  \bibinfo{pages}{207--219}.
\bibitem[{Covert et~al.(2021)Covert, Lundberg and Lee}]{covert2021explaining}
\bibinfo{author}{Covert, I.}, \bibinfo{author}{Lundberg, S.},
  \bibinfo{author}{Lee, S.I.}, \bibinfo{year}{2021}.
\newblock \bibinfo{title}{Explaining by removing: A unified framework for model
  explanation}.
\newblock \bibinfo{journal}{Journal of Machine Learning Research}
  \bibinfo{volume}{22}, \bibinfo{pages}{1--90}.
\bibitem[{Dretske(1981)}]{dretske1981}
\bibinfo{author}{Dretske, F.I.}, \bibinfo{year}{1981}.
\newblock \bibinfo{title}{Knowledge and the Flow of Information}.
\newblock \bibinfo{publisher}{MIT Press}, \bibinfo{address}{Cambridge, MA}.
\bibitem[{Elazar et~al.(2021)Elazar, Ravfogel, Jacovi and
  Goldberg}]{elazar2021amnesic}
\bibinfo{author}{Elazar, Y.}, \bibinfo{author}{Ravfogel, S.},
  \bibinfo{author}{Jacovi, A.}, \bibinfo{author}{Goldberg, Y.},
  \bibinfo{year}{2021}.
\newblock \bibinfo{title}{Amnesic probing: Behavioral explanation with amnesic
  counterfactuals}.
\newblock \bibinfo{journal}{Transactions of the Association for Computational
  Linguistics} \bibinfo{volume}{9}, \bibinfo{pages}{160--175}.
\bibitem[{Fodor(1990)}]{fodor1990}
\bibinfo{author}{Fodor, J.A.}, \bibinfo{year}{1990}.
\newblock \bibinfo{title}{A Theory of Content and Other Essays}.
\newblock \bibinfo{publisher}{MIT Press}, \bibinfo{address}{Cambridge, MA}.
\bibitem[{Geirhos et~al.(2020)Geirhos, Jacobsen, Michaelis, Zemel, Brendel,
  Bethge and Wichmann}]{geirhos2020shortcut}
\bibinfo{author}{Geirhos, R.}, \bibinfo{author}{Jacobsen, J.H.},
  \bibinfo{author}{Michaelis, C.}, \bibinfo{author}{Zemel, R.},
  \bibinfo{author}{Brendel, W.}, \bibinfo{author}{Bethge, M.},
  \bibinfo{author}{Wichmann, F.A.}, \bibinfo{year}{2020}.
\newblock \bibinfo{title}{Shortcut learning in deep neural networks}.
\newblock \bibinfo{journal}{Nature Machine Intelligence} \bibinfo{volume}{2},
  \bibinfo{pages}{665--673}.
\bibitem[{Gr{\"o}ger et~al.(2026)Gr{\"o}ger, Wen and
  Brbi{\'c}}]{groger2026aristotelian}
\bibinfo{author}{Gr{\"o}ger, F.}, \bibinfo{author}{Wen, S.},
  \bibinfo{author}{Brbi{\'c}, M.}, \bibinfo{year}{2026}.
\newblock \bibinfo{title}{Revisiting the {Platonic} representation hypothesis:
  An {Aristotelian} view}, in: \bibinfo{booktitle}{Proceedings of the 43rd
  International Conference on Machine Learning}, pp.
  \bibinfo{pages}{36724--36766}.
\bibitem[{Hewitt and Liang(2019)}]{hewitt2019control}
\bibinfo{author}{Hewitt, J.}, \bibinfo{author}{Liang, P.},
  \bibinfo{year}{2019}.
\newblock \bibinfo{title}{Designing and interpreting probes with control
  tasks}, in: \bibinfo{booktitle}{Proceedings of the 2019 Conference on
  Empirical Methods in Natural Language Processing and the 9th International
  Joint Conference on Natural Language Processing}, pp.
  \bibinfo{pages}{2733--2743}.
\bibitem[{Honnibal et~al.(2020)Honnibal, Montani, Van~Landeghem and
  Boyd}]{honnibal2020spacy}
\bibinfo{author}{Honnibal, M.}, \bibinfo{author}{Montani, I.},
  \bibinfo{author}{Van~Landeghem, S.}, \bibinfo{author}{Boyd, A.},
  \bibinfo{year}{2020}.
\newblock \bibinfo{title}{{spaCy}: Industrial-strength natural language
  processing in {Python}}.
\newblock \DOIprefix\doi{10.5281/zenodo.1212303}.
\bibitem[{Huh et~al.(2024)Huh, Cheung, Wang and Isola}]{huh2024platonic}
\bibinfo{author}{Huh, M.}, \bibinfo{author}{Cheung, B.}, \bibinfo{author}{Wang,
  T.}, \bibinfo{author}{Isola, P.}, \bibinfo{year}{2024}.
\newblock \bibinfo{title}{Position: The {Platonic} representation hypothesis},
  in: \bibinfo{booktitle}{Proceedings of the 41st International Conference on
  Machine Learning}, pp. \bibinfo{pages}{20617--20642}.
\bibitem[{Ilharco et~al.(2021)Ilharco, Zellers, Farhadi and
  Hajishirzi}]{ilharco2021probing}
\bibinfo{author}{Ilharco, G.}, \bibinfo{author}{Zellers, R.},
  \bibinfo{author}{Farhadi, A.}, \bibinfo{author}{Hajishirzi, H.},
  \bibinfo{year}{2021}.
\newblock \bibinfo{title}{Probing contextual language models for common ground
  with visual representations}, in: \bibinfo{booktitle}{Proceedings of the 2021
  Conference of the North American Chapter of the Association for Computational
  Linguistics: Human Language Technologies}, pp. \bibinfo{pages}{5367--5377}.
\bibitem[{Johnson et~al.(2017)Johnson, Hariharan, van~der Maaten, Fei-Fei,
  Zitnick and Girshick}]{johnson2017clevr}
\bibinfo{author}{Johnson, J.}, \bibinfo{author}{Hariharan, B.},
  \bibinfo{author}{van~der Maaten, L.}, \bibinfo{author}{Fei-Fei, L.},
  \bibinfo{author}{Zitnick, C.L.}, \bibinfo{author}{Girshick, R.},
  \bibinfo{year}{2017}.
\newblock \bibinfo{title}{{CLEVR}: A diagnostic dataset for compositional
  language and elementary visual reasoning}, in:
  \bibinfo{booktitle}{Proceedings of the IEEE Conference on Computer Vision and
  Pattern Recognition}, pp. \bibinfo{pages}{2901--2910}.
\bibitem[{Kalfoglou and Schorlemmer(2003)}]{kalfoglou2003ifmap}
\bibinfo{author}{Kalfoglou, Y.}, \bibinfo{author}{Schorlemmer, M.},
  \bibinfo{year}{2003}.
\newblock \bibinfo{title}{{IF-Map}: An ontology-mapping method based on
  information-flow theory}, in: \bibinfo{booktitle}{Journal on Data Semantics
  I}. \bibinfo{publisher}{Springer}. volume \bibinfo{volume}{2800} of
  \textit{\bibinfo{series}{Lecture Notes in Computer Science}}, pp.
  \bibinfo{pages}{98--127}.
\bibitem[{Koepke et~al.(2026)Koepke, Zverev, Ginosar and
  Efros}]{koepke2026cave}
\bibinfo{author}{Koepke, A.S.}, \bibinfo{author}{Zverev, D.},
  \bibinfo{author}{Ginosar, S.}, \bibinfo{author}{Efros, A.A.},
  \bibinfo{year}{2026}.
\newblock \bibinfo{title}{Back into {Plato's} cave: Examining cross-modal
  representational convergence at scale}.
\newblock \href{http://arxiv.org/abs/2604.18572}{{\tt arXiv:2604.18572}}.
\bibitem[{Kornblith et~al.(2019)Kornblith, Norouzi, Lee and
  Hinton}]{kornblith2019similarity}
\bibinfo{author}{Kornblith, S.}, \bibinfo{author}{Norouzi, M.},
  \bibinfo{author}{Lee, H.}, \bibinfo{author}{Hinton, G.},
  \bibinfo{year}{2019}.
\newblock \bibinfo{title}{Similarity of neural network representations
  revisited}, in: \bibinfo{booktitle}{Proceedings of the 36th International
  Conference on Machine Learning}, pp. \bibinfo{pages}{3519--3529}.
\bibitem[{Kriegeskorte et~al.(2008)Kriegeskorte, Mur and
  Bandettini}]{kriegeskorte2008rsa}
\bibinfo{author}{Kriegeskorte, N.}, \bibinfo{author}{Mur, M.},
  \bibinfo{author}{Bandettini, P.A.}, \bibinfo{year}{2008}.
\newblock \bibinfo{title}{Representational similarity analysis -- connecting
  the branches of systems neuroscience}.
\newblock \bibinfo{journal}{Frontiers in Systems Neuroscience}
  \bibinfo{volume}{2}, \bibinfo{pages}{4}.
\bibitem[{Kutlu(2026)}]{kutlu2026lossy}
\bibinfo{author}{Kutlu, F.}, \bibinfo{year}{2026}.
\newblock \bibinfo{title}{{Platonic} representations under lossy observations:
  Reliability-corrected estimation of cross-modal alignment}.
\newblock \href{http://arxiv.org/abs/2611.37526}{{\tt arXiv:2611.37526}}.
\bibitem[{Lakens(2017)}]{lakens2017equivalence}
\bibinfo{author}{Lakens, D.}, \bibinfo{year}{2017}.
\newblock \bibinfo{title}{Equivalence tests: A practical primer for $t$ tests,
  correlations, and meta-analyses}.
\newblock \bibinfo{journal}{Social Psychological and Personality Science}
  \bibinfo{volume}{8}, \bibinfo{pages}{355--362}.
\bibitem[{Landau and Keren(2026)}]{landau2026representation}
\bibinfo{author}{Landau, G.}, \bibinfo{author}{Keren, A.},
  \bibinfo{year}{2026}.
\newblock \bibinfo{title}{The concept of representation in {ML}: Beyond {Plato}
  and {Aristotle}}.
\newblock \href{http://arxiv.org/abs/2607.17800}{{\tt arXiv:2607.17800}}.
  \bibinfo{note}{{W}orkshop on Philosophy Meets Machine Learning: What Counts
  as Trustworthy?, ICML 2026}.
\bibitem[{Li et~al.(2024)Li, Kementchedjhieva, Fierro and
  S{\o}gaard}]{li2024share}
\bibinfo{author}{Li, J.}, \bibinfo{author}{Kementchedjhieva, Y.},
  \bibinfo{author}{Fierro, C.}, \bibinfo{author}{S{\o}gaard, A.},
  \bibinfo{year}{2024}.
\newblock \bibinfo{title}{Do vision and language models share concepts? {A}
  vector space alignment study}.
\newblock \bibinfo{journal}{Transactions of the Association for Computational
  Linguistics} \bibinfo{volume}{12}, \bibinfo{pages}{1232--1249}.
\bibitem[{Li(2026)}]{li2026samestate}
\bibinfo{author}{Li, X.}, \bibinfo{year}{2026}.
\newblock \bibinfo{title}{Same-state pairs make one {JEPA} proof of the
  {Platonic} representation hypothesis vacuous}.
\newblock \href{http://arxiv.org/abs/2611.16182}{{\tt arXiv:2611.16182}}.
\bibitem[{Lin et~al.(2014)Lin, Maire, Belongie, Hays, Perona, Ramanan,
  Doll{\'a}r and Zitnick}]{lin2014coco}
\bibinfo{author}{Lin, T.Y.}, \bibinfo{author}{Maire, M.},
  \bibinfo{author}{Belongie, S.}, \bibinfo{author}{Hays, J.},
  \bibinfo{author}{Perona, P.}, \bibinfo{author}{Ramanan, D.},
  \bibinfo{author}{Doll{\'a}r, P.}, \bibinfo{author}{Zitnick, C.L.},
  \bibinfo{year}{2014}.
\newblock \bibinfo{title}{Microsoft {COCO}: Common objects in context}, in:
  \bibinfo{booktitle}{Computer Vision -- ECCV 2014},
  \bibinfo{publisher}{Springer}. pp. \bibinfo{pages}{740--755}.
\bibitem[{Lundberg and Lee(2017)}]{lundberg2017unified}
\bibinfo{author}{Lundberg, S.M.}, \bibinfo{author}{Lee, S.I.},
  \bibinfo{year}{2017}.
\newblock \bibinfo{title}{A unified approach to interpreting model
  predictions}, in: \bibinfo{booktitle}{Advances in Neural Information
  Processing Systems}, pp. \bibinfo{pages}{4765--4774}.
\bibitem[{Maniparambil et~al.(2024)Maniparambil, Akshulakov, Djilali,
  El~Amine~Seddik, Narayan, Mangalam and O'Connor}]{maniparambil2024vision}
\bibinfo{author}{Maniparambil, M.}, \bibinfo{author}{Akshulakov, R.},
  \bibinfo{author}{Djilali, Y.A.D.}, \bibinfo{author}{El~Amine~Seddik, M.},
  \bibinfo{author}{Narayan, S.}, \bibinfo{author}{Mangalam, K.},
  \bibinfo{author}{O'Connor, N.E.}, \bibinfo{year}{2024}.
\newblock \bibinfo{title}{Do vision and language encoders represent the world
  similarly?}, in: \bibinfo{booktitle}{Proceedings of the IEEE/CVF Conference
  on Computer Vision and Pattern Recognition}, pp.
  \bibinfo{pages}{14334--14343}.
\bibitem[{Merullo et~al.(2023)Merullo, Castricato, Eickhoff and
  Pavlick}]{merullo2023linearly}
\bibinfo{author}{Merullo, J.}, \bibinfo{author}{Castricato, L.},
  \bibinfo{author}{Eickhoff, C.}, \bibinfo{author}{Pavlick, E.},
  \bibinfo{year}{2023}.
\newblock \bibinfo{title}{Linearly mapping from image to text space}, in:
  \bibinfo{booktitle}{International Conference on Learning Representations}.
\bibitem[{Oquab et~al.(2024)Oquab, Darcet, Moutakanni, Vo, Szafraniec,
  Khalidov, Fernandez, Haziza, Massa, El-Nouby et~al.}]{oquab2024dinov2}
\bibinfo{author}{Oquab, M.}, \bibinfo{author}{Darcet, T.},
  \bibinfo{author}{Moutakanni, T.}, \bibinfo{author}{Vo, H.},
  \bibinfo{author}{Szafraniec, M.}, \bibinfo{author}{Khalidov, V.},
  \bibinfo{author}{Fernandez, P.}, \bibinfo{author}{Haziza, D.},
  \bibinfo{author}{Massa, F.}, \bibinfo{author}{El-Nouby, A.}, et~al.,
  \bibinfo{year}{2024}.
\newblock \bibinfo{title}{{DINOv2}: Learning robust visual features without
  supervision}.
\newblock \bibinfo{howpublished}{Transactions on Machine Learning Research}.
\newblock \href{http://arxiv.org/abs/2304.07193}{{\tt arXiv:2304.07193}}.
\bibitem[{{Qwen Team}(2024)}]{qwen2024}
\bibinfo{author}{{Qwen Team}}, \bibinfo{year}{2024}.
\newblock \bibinfo{title}{{Qwen2.5} technical report}.
\newblock \href{http://arxiv.org/abs/2412.15115}{{\tt arXiv:2412.15115}}.
\bibitem[{Raghu et~al.(2017)Raghu, Gilmer, Yosinski and
  Sohl-Dickstein}]{raghu2017svcca}
\bibinfo{author}{Raghu, M.}, \bibinfo{author}{Gilmer, J.},
  \bibinfo{author}{Yosinski, J.}, \bibinfo{author}{Sohl-Dickstein, J.},
  \bibinfo{year}{2017}.
\newblock \bibinfo{title}{{SVCCA}: Singular vector canonical correlation
  analysis for deep learning dynamics and interpretability}, in:
  \bibinfo{booktitle}{Advances in Neural Information Processing Systems}, pp.
  \bibinfo{pages}{6076--6085}.
\bibitem[{Shapley(1953)}]{shapley1953}
\bibinfo{author}{Shapley, L.S.}, \bibinfo{year}{1953}.
\newblock \bibinfo{title}{A value for $n$-person games}, in:
  \bibinfo{editor}{Kuhn, H.W.}, \bibinfo{editor}{Tucker, A.W.} (Eds.),
  \bibinfo{booktitle}{Contributions to the Theory of Games, Volume II}.
  \bibinfo{publisher}{Princeton University Press}. number~\bibinfo{number}{28}
  in \bibinfo{series}{Annals of Mathematics Studies}, pp.
  \bibinfo{pages}{307--317}.
\bibitem[{Shi et~al.(2026)Shi, Han, Li, Thompson and
  Hern{\'a}ndez-Lobato}]{shi2026lattice}
\bibinfo{author}{Shi, D.}, \bibinfo{author}{Han, A.}, \bibinfo{author}{Li, X.},
  \bibinfo{author}{Thompson, L.}, \bibinfo{author}{Hern{\'a}ndez-Lobato, J.M.},
  \bibinfo{year}{2026}.
\newblock \bibinfo{title}{From {Plato} to {Aristotle}: Toward a general theory
  of representation hypotheses}.
\newblock \href{http://arxiv.org/abs/2610.20286}{{\tt arXiv:2610.20286}}.
\bibitem[{Song et~al.(2012)Song, Smola, Gretton, Bedo and
  Borgwardt}]{song2012feature}
\bibinfo{author}{Song, L.}, \bibinfo{author}{Smola, A.},
  \bibinfo{author}{Gretton, A.}, \bibinfo{author}{Bedo, J.},
  \bibinfo{author}{Borgwardt, K.}, \bibinfo{year}{2012}.
\newblock \bibinfo{title}{Feature selection via dependence maximization}.
\newblock \bibinfo{journal}{Journal of Machine Learning Research}
  \bibinfo{volume}{13}, \bibinfo{pages}{1393--1434}.
\bibitem[{Spearman(1904)}]{spearman1904}
\bibinfo{author}{Spearman, C.}, \bibinfo{year}{1904}.
\newblock \bibinfo{title}{The proof and measurement of association between two
  things}.
\newblock \bibinfo{journal}{The American Journal of Psychology}
  \bibinfo{volume}{15}, \bibinfo{pages}{72--101}.
\bibitem[{Sun et~al.(2024)Sun, Chen, Kolter and Liu}]{sun2024massive}
\bibinfo{author}{Sun, M.}, \bibinfo{author}{Chen, X.}, \bibinfo{author}{Kolter,
  J.Z.}, \bibinfo{author}{Liu, Z.}, \bibinfo{year}{2024}.
\newblock \bibinfo{title}{Massive activations in large language models}, in:
  \bibinfo{booktitle}{Proceedings of the First Conference on Language
  Modeling}.
\bibitem[{Thrush et~al.(2022)Thrush, Jiang, Bartolo, Singh, Williams, Kiela and
  Ross}]{thrush2022winoground}
\bibinfo{author}{Thrush, T.}, \bibinfo{author}{Jiang, R.},
  \bibinfo{author}{Bartolo, M.}, \bibinfo{author}{Singh, A.},
  \bibinfo{author}{Williams, A.}, \bibinfo{author}{Kiela, D.},
  \bibinfo{author}{Ross, C.}, \bibinfo{year}{2022}.
\newblock \bibinfo{title}{{Winoground}: Probing vision and language models for
  visio-linguistic compositionality}, in: \bibinfo{booktitle}{Proceedings of
  the IEEE/CVF Conference on Computer Vision and Pattern Recognition}, pp.
  \bibinfo{pages}{5238--5248}.
\bibitem[{Timkey and van Schijndel(2021)}]{timkey2021rogue}
\bibinfo{author}{Timkey, W.}, \bibinfo{author}{van Schijndel, M.},
  \bibinfo{year}{2021}.
\newblock \bibinfo{title}{All bark and no bite: Rogue dimensions in
  {Transformer} language models obscure representational quality}, in:
  \bibinfo{booktitle}{Proceedings of the 2021 Conference on Empirical Methods
  in Natural Language Processing}, pp. \bibinfo{pages}{4527--4546}.
\bibitem[{Tjandrasuwita et~al.(2025)Tjandrasuwita, Ekbote, Ziyin and
  Liang}]{tjandrasuwita2025emergence}
\bibinfo{author}{Tjandrasuwita, M.}, \bibinfo{author}{Ekbote, C.},
  \bibinfo{author}{Ziyin, L.}, \bibinfo{author}{Liang, P.P.},
  \bibinfo{year}{2025}.
\newblock \bibinfo{title}{Understanding the emergence of multimodal
  representation alignment}, in: \bibinfo{booktitle}{Proceedings of the 42nd
  International Conference on Machine Learning}, pp.
  \bibinfo{pages}{59723--59760}.
\bibitem[{You et~al.(2026)You, Jang, Mo and Jung}]{you2026structure}
\bibinfo{author}{You, J.}, \bibinfo{author}{Jang, M.}, \bibinfo{author}{Mo,
  S.}, \bibinfo{author}{Jung, J.H.}, \bibinfo{year}{2026}.
\newblock \bibinfo{title}{What converges in the {Platonic} representation
  hypothesis? {S}tructure over geometry}.
\newblock \href{http://arxiv.org/abs/2609.27252}{{\tt arXiv:2609.27252}}.
\bibitem[{Yuksekgonul et~al.(2023)Yuksekgonul, Bianchi, Kalluri, Jurafsky and
  Zou}]{yuksekgonul2023bags}
\bibinfo{author}{Yuksekgonul, M.}, \bibinfo{author}{Bianchi, F.},
  \bibinfo{author}{Kalluri, P.}, \bibinfo{author}{Jurafsky, D.},
  \bibinfo{author}{Zou, J.}, \bibinfo{year}{2023}.
\newblock \bibinfo{title}{When and why vision-language models behave like
  {Bags-of-Words}, and what to do about it?}, in:
  \bibinfo{booktitle}{International Conference on Learning Representations}.
\bibitem[{Zhai et~al.(2023)Zhai, Mustafa, Kolesnikov and
  Beyer}]{zhai2023siglip}
\bibinfo{author}{Zhai, X.}, \bibinfo{author}{Mustafa, B.},
  \bibinfo{author}{Kolesnikov, A.}, \bibinfo{author}{Beyer, L.},
  \bibinfo{year}{2023}.
\newblock \bibinfo{title}{Sigmoid loss for language image pre-training}, in:
  \bibinfo{booktitle}{Proceedings of the IEEE/CVF International Conference on
  Computer Vision}, pp. \bibinfo{pages}{11975--11986}.

\end{thebibliography}

\end{document}